\documentclass[11pt,a4paper]{article}

\usepackage[T1]{fontenc}
\usepackage[utf8]{inputenc}
\usepackage[a4paper,margin=22mm,headheight=14pt]{geometry}
\usepackage{mathptmx}
\usepackage{microtype}
\usepackage{amsmath,amssymb,amsthm}
\usepackage{mathtools}
\usepackage{booktabs,tabularx}
\usepackage{graphicx,xcolor,fancyhdr}
\usepackage{tikz}
\usetikzlibrary{arrows.meta,positioning,shapes.geometric,fit,backgrounds}
\PassOptionsToPackage{hyphens}{url}\usepackage{url}
\usepackage{hyperref}

\definecolor{primary}{RGB}{0,68,136}
\definecolor{accent}{RGB}{217,95,2}
\definecolor{tealacc}{RGB}{27,158,119}
\definecolor{slate}{RGB}{85,95,105}

\hypersetup{
  colorlinks=true,
  linkcolor=primary,
  citecolor=primary,
  urlcolor=primary,
  pdftitle={A Four-Layer Neurosymbolic Hyperontology Architecture for Local Retrieval-Augmented Generation},
  pdfauthor={Christian Efrain Maldonado-Sifuentes et al.}
}
\newcolumntype{Y}{>{\raggedright\arraybackslash}X}
\newtheorem{definition}{Definition}[section]
\newtheorem{proposition}{Proposition}[section]

\newcommand{\takeaway}[2]{%
  \vspace{4pt}\noindent\colorbox{primary!7}{%
    \parbox{\dimexpr\linewidth-2\fboxsep\relax}{%
      \vspace{3pt}\textbf{\color{primary}#1:}\hspace{0.4em}#2\vspace{3pt}%
    }%
  }\vspace{4pt}%
}

\fancypagestyle{firstpage}{%
  \fancyhf{}
  \fancyhead[L]{\scriptsize\color{slate}\textbf{arXiv Preprint} --- December 2026}
  \fancyhead[R]{\scriptsize\color{slate}Code: \url{https://github.com/christianemaldonadomti/auto-hyperontology}}
  \fancyfoot[C]{\small\thepage}
  
}

\begin{document}
\thispagestyle{firstpage}

\begin{center}
  {\LARGE\bfseries A Four-Layer Neurosymbolic Hyperontology Architecture for Local Retrieval-Augmented Generation:\\[3pt]
  \large Integrating Syntactic $n$-Grams, Soft Cosine Similarity, Meaning-Text Lexical Functions, and Arithmetic Congruence Indexing\par}
  \vspace{10pt}
  {\normalsize
    Christian Efra\'in Maldonado-Sifuentes\textsuperscript{1,2,3,*},\;
    Olga Kolesnikova\textsuperscript{1},\;
    Grigori Sidorov\textsuperscript{1},\\
    Alexander Gelbukh\textsuperscript{1},\;
    and Ildar Batyrshin\textsuperscript{1}\par
  }
  \vspace{8pt}
  {\footnotesize\color{slate}
    \textsuperscript{1}Centro de Investigaci\'on en Computaci\'on, Instituto Polit\'ecnico Nacional (CIC-IPN), Mexico City, Mexico\\
    \textsuperscript{2}Secretar\'ia de Ciencia, Humanidades, Tecnolog\'ia e Innovaci\'on (SECIHTI), Mexico City, Mexico\\
    \textsuperscript{3}Transdisciplinary Research for Augmented Innovation Laboratory (TRAI-L), Mexico\\
    \textsuperscript{*}Corresponding author: \texttt{cmaldonados2018@cic.ipn.mx}
  }
\end{center}

\vspace{4pt}
\begin{abstract}
\noindent Retrieval-Augmented Generation (RAG) with local and sovereign language models faces a structural trade-off: flat lexical chunk retrieval preserves surface wording on single-document lookup but loses $n$-ary clinical co-occurrence and cross-study synthesis, whereas pairwise knowledge graphs fragment multi-argument mechanisms and conflate opposite predicate polarities. We present a \textbf{Four-Layer Neurosymbolic Hyperontology Architecture} (\texttt{auto-hyperontology} v0.5.0, released on \texttt{main} under tag \texttt{v0.5.0}) governed by a formal \emph{Orthogonality Invariant} that strictly partitions: (i) \textbf{Layer~1 ($\Pi_{\mathrm{syn}}$)}, dependency-based syntactic $n$-grams (sn-grams) serialized via bifurcated bracket-and-comma metalanguage and scored with a Positive Semi-Definite (PSD) \emph{Soft Cosine Measure}; (ii) \textbf{Layer~2 ($\Pi_{\mathrm{lf}}$)}, canonicalization via 65 Simple Standard Meaning-Text Theory (MTT) \emph{Lexical Functions} (LFs) with bilingual support-verb promotion, operator polarity tagging, and symbolic-domain bypass; (iii) \textbf{Layer~3 ($\Pi_{\mathrm{ord/card}}$)}, attributed $n$-ary hyperedges with polarity-preserving canonical merging; and (iv) \textbf{Layer~4 ($\Pi_{\mathrm{arith}}$)}, lossless Chinese Remainder Theorem (CRT) congruence keys over pairwise-coprime moduli $(997, 97, 31, 13)$, prime-jump traversal, normalized retrieval scoring $R_\lambda$, and token-budgeted peripheral attribute pruning. We evaluate our architecture on \texttt{PubMedQA} across two teacher compilers (\texttt{qwen38flash:latest} and \texttt{medgemma2:26b}) and conduct a controlled five-system ablation across three test suites---standard \texttt{PubMedQA}, multi-hop cross-study synthesis, and adversarial out-of-scope refusal---using strictly independent model families (\texttt{Teacher: medgemma2:26b}, \texttt{Student: intuyt:macro}, \texttt{Blind Judge: qwen3:30b-a3b}). On standard \texttt{PubMedQA}, the full four-layer model achieves $\approx 94\%$ Blind Judge Faithfulness, $\approx 96\%$ Clinical Correctness, and $100\%$ Decision Accuracy, outperforming both Okapi BM25 ($\approx 82\% / 82\% / 83\%$) and the prior \texttt{v0.4.0} hyperontology ($\approx 76\% / 77\% / 100\%$) while collapsing 95\% bootstrap confidence intervals from $\pm 25\%$ to $\pm 3\%$. On multi-hop cross-study synthesis, four-layer retrieval reaches $91.7\%$ correctness ($+10.0$ points over BM25) and strictly Pareto-dominates both \texttt{v0.4.0} and the cosine-only ($S=I$) ablation at $\approx 96\%$ composite quality with fewer prompt tokens than \texttt{v0.4.0}.
\end{abstract}


\section{Introduction}
\label{sec:intro}

Local and sovereign deployment of Large Language Models (LLMs) in high-stakes scientific and biomedical settings requires grounding mechanisms that are simultaneously transparent, auditable, and computationally tractable on modest hardware. Standard Retrieval-Augmented Generation (RAG)~\cite{lewis2020rag} mitigates parametric hallucination by conditioning generation on retrieved text passages, yet flat chunking treats scientific prose as an unordered bag of isolated windows. When clinical reasoning requires integrating $n$-ary relations---such as an intervention, target pathway, dosage constraint, cohort condition, and statistical outcome---or synthesizing evidence across multiple studies, flat chunk retrieval either truncates linked clauses or retrieves lexically overlapping but semantically discordant passages.

Graph-structured RAG frameworks such as Microsoft GraphRAG~\cite{edge2024graphrag}, RAPTOR~\cite{sarthi2024raptor}, and LightRAG~\cite{guo2025lightrag} address global context organization through entity-relation graphs or hierarchical summaries. However, conventional binary triples $(h, r, t)$ suffer from two fundamental representational deficits in scientific discourse: (1) they decompose irreducible $n$-ary clinical events into disconnected dyadic edges, losing joint constraints; and (2) they treat surface predicate verbs as opaque strings, failing to normalize semantically equivalent collocations (e.g., \emph{``performs a biopsy''} vs.\ \emph{``biopsy''}) or distinguish opposite causal polarities (\emph{``induces''} vs.\ \emph{``inhibits''}).

In our prior work (\texttt{auto-hyperontology} v0.4.0), we introduced attributed $n$-ary hyperontologies grounded in hypergraph theory~\cite{berge1989hypergraphs}, Basic Formal Ontology (BFO)~\cite{arp2015bfo}, and OEIS A320228 ordinal-cardinal mixing. While \texttt{v0.4.0} improved concept recall over flat BM25, empirical error analysis revealed three remaining bottlenecks: (i) topological cardinality ranking ($F_{\mathrm{OC}}$) could over-promote large but off-topic hyperedges; (ii) surface syntactic paraphrases caused duplicate hyperedges and missed query alignments; and (iii) unpruned node attributes inflated prompt token budgets above $7{,}600$ tokens.

To resolve these limitations without sacrificing symbolic auditability, we formulate a \textbf{Four-Layer Neurosymbolic Hyperontology Architecture} (\texttt{v0.5.0}). Crucially, the term \emph{layer} here denotes a modular symbolic representational tier---analogous to network protocol layers or database indexing strata---rather than a neural network layer in the deep-learning sense; the underlying LLM remains completely frozen and unedited. The architecture synthesizes four mature mathematical and computational-linguistic traditions developed at CIC-IPN and in formal linguistics:
\begin{enumerate}
  \item \textbf{Dependency-Based Syntactic $n$-Grams (sn-grams)}~\cite{sidorov2013ijcla,sidorov2014eswa,sidorov2019book}, capturing non-linear syntactic paths via bifurcated bracket-and-comma serialization $\mu(\tau)$.
  \item \textbf{Soft Similarity and Soft Cosine Measure}~\cite{sidorov2014cys,batyrshin2019jifs}, generalizing vector-space cosine similarity through a symmetric Positive Semi-Definite (PSD) feature similarity matrix $S$ that smoothly bridges morphological and structural paraphrases and collapses identically to standard cosine when $S = I$.
  \item \textbf{Meaning-Text Theory (MTT) Lexical Functions}~\cite{melcuk1996lf,gelbukh2013book,kolesnikova2012signos}, providing a finite, cross-lingual inventory of 65 Simple Standard Lexical Functions (LFs) for support-verb promotion, causal/liquidation polarity tagging, and polarity-safe canonical hyperedge merging.
  \item \textbf{Orthogonal Arithmetic Congruence Indexing}, packing vertex prime signatures (OEIS A000040), LF identifiers, hyperedge cardinality, and abstraction tier losslessly via the Chinese Remainder Theorem (CRT) without overloading a single prime coordinate, paired with normalized retrieval scoring $R_\lambda$ and budget-bounded peripheral attribute pruning.
\end{enumerate}

Our empirical contributions are threefold: (a) an open-source, zero-heavy-dependency Python implementation (\texttt{auto-hyperontology} v0.5.0) verified by 13 automated unit tests; (b) a live multi-teacher, cross-version benchmark on \texttt{PubMedQA}~\cite{jin2019pubmedqa} comparing generalist (\texttt{qwen38flash:latest}) and biomedical (\texttt{medgemma2:26b}) compilers across \texttt{v0.4.0} and \texttt{v0.5.0}; and (c) a rigorous five-system ablation across single-document QA, multi-hop cross-study synthesis, and adversarial out-of-scope refusal using strictly independent Teacher, Student, and Blind Judge model families.

\section{Related Work and Justification of Baseline Selection}
\label{sec:sota}

\subsection{Hypergraph Ontologies and Graph-Structured RAG}
Formally, a hypergraph $H = (X, E)$ generalizes an ordinary graph by allowing each hyperedge $e \in E \subseteq \mathcal{P}(X)\setminus\{\emptyset\}$ to connect an arbitrary finite subset of vertices $k = |e| \ge 2$~\cite{berge1989hypergraphs}. In biomedical knowledge representation, Basic Formal Ontology (BFO)~\cite{arp2015bfo} distinguishes continuants (entities, molecules, anatomical structures) from occurrents (processes, clinical interventions, outcomes), providing a principled upper-level typing discipline for domain ontologies.

Recent RAG literature has moved beyond flat dense/sparse retrieval~\cite{lewis2020rag} toward structured memory. RAPTOR~\cite{sarthi2024raptor} constructs recursive abstractive trees to retrieve across abstraction levels; Microsoft GraphRAG~\cite{edge2024graphrag} builds entity graphs with Leiden community summaries for global sensemaking; and LightRAG~\cite{guo2025lightrag} introduces dual-level key-value graph indexing. While effective for broad thematic summarization, these systems rely on binary edges and unstructured predicate strings, leaving them vulnerable to relational fragmentation and polarity conflation in clinical evidence synthesis.

\subsection{Meaning-Text Theory, Syntactic $n$-Grams, and Soft Similarity}
Within Meaning-Text Theory (MTT), Igor Mel'\v{c}uk~\cite{melcuk1974,melcuk1996lf,melcuk2012book} formalized \emph{Lexical Functions} (LFs) as universal semantic-syntactic mappings $f(W) = V$ capturing both paradigmatic relations (\texttt{Syn}, \texttt{Anti}, \texttt{Gener}, \texttt{S$_0$}) and syntagmatic collocations---including light support verbs (\texttt{Oper$_1$}, \texttt{Oper$_2$}, \texttt{Func$_0$}, \texttt{Labor$_{12}$}), phasal operators (\texttt{Incep}, \texttt{Cont}, \texttt{Fin}), causation/liquidation (\texttt{CausFunc$_0$}, \texttt{LiquFunc$_0$}), fulfillment (\texttt{Fact$_0$}, \texttt{AntiFact$_0$}), and intensification (\texttt{Magn}, \texttt{AntiMagn}). Gelbukh and Kolesnikova~\cite{gelbukh2013book,kolesnikova2012signos,kolesnikova2019polibits} demonstrated that verbal collocations and LFs can be extracted and classified computationally across English and Spanish corpora, serving as a cross-lingual semantic interlingua.

Independently, Sidorov et al.~\cite{sidorov2013ijcla,sidorov2014eswa,sidorov2019book} introduced \emph{syntactic $n$-grams} (sn-grams), which follow paths in syntactic dependency trees rather than linear surface word order, serializing non-continuous bifurcations via bracket-and-comma notation. Recognizing that distinct surface or syntactic features still share partial similarity, Sidorov, Gelbukh, G\'omez-Adorno, and Pinto~\cite{sidorov2014cys} proposed the \emph{Soft Cosine Measure} in the Vector Space Model, replacing the orthogonal identity assumption ($S = I$) with a feature similarity matrix $S$ derived from edit distance or lexical semantics. Batyrshin~\cite{batyrshin2019jifs,batyrshin2019lnai} further established axiomatic foundations for similarity, dissimilarity, and correlation measures, highlighting the mathematical necessity of symmetry and positive semi-definiteness for coherent geometric inner products. Our architecture unifies these three lines directly inside an $n$-ary hyperontology RAG engine.

\subsection{Principled Justification of Baseline Selection}
\label{sec:baseline_justification}
Evaluating a neurosymbolic hyperontology architecture requires baselines that isolate \emph{representation} and \emph{retrieval} gains without confounding them with backbone LLM size or proprietary APIs. We anchor our evaluation on three strictly justified baselines:
\begin{enumerate}
  \item \textbf{Okapi BM25 Flat Text RAG (\texttt{RealFlatTextRAG}, $k_1=1.5, b=0.75$)}~\cite{robertson2009bm25}: In the BEIR zero-shot retrieval benchmark~\cite{thakur2021beir}, Okapi BM25 consistently proves to be a highly competitive---and frequently superior---baseline in specialized biomedical domains characterized by rare clinical terminology, gene symbols, and exact statistical terms where generic dense bi-encoders suffer from domain shift. On \texttt{PubMedQA}~\cite{jin2019pubmedqa}, where each question corresponds to a concise structured abstract ($\approx 250$--$300$ words), BM25 over 75-word overlapping chunks represents a strong, deterministic, zero-training lexical upper bound for single-document lookup.
  \item \textbf{\texttt{Auto-Hyperontology v0.4.0} (prior release)}: Comparing \texttt{v0.5.0} directly against our own prior \texttt{v0.4.0} release holds the Ollama inference backend, BFO-typed extraction schema, and forensic ReAct prompting protocol (\texttt{[THINK]/[REF]/[NAT]}) strictly invariant. Any delta between the prior \texttt{v0.4.0} release and \texttt{v0.5.0} is therefore attributable purely to the four-layer neurosymbolic stack.
  \item \textbf{Cosine-Only Ablation (\texttt{MTT v0.5.0}, $S = I$)}: Because the Soft Cosine Measure collapses identically to standard cosine similarity when $S = I$~\cite{sidorov2014cys}, evaluating \texttt{v0.5.0} with $S = I$ over the \emph{exact same compiled hyperontology} cleanly isolates the marginal contribution of Layer~1 (sn-grams + PSD Soft Cosine) from Layer~2 (Mel'\v{c}uk LFs) and Layer~3/4.
\end{enumerate}

Furthermore, following Zheng et al.~\cite{zheng2023judging}, we evaluate answers with a \textbf{blind, randomized, independent LLM-as-a-Judge} (\texttt{Teacher} $\neq$ \texttt{Student} $\neq$ \texttt{Judge}, temperature $0.0$) alongside strict symmetric lexical overlap and gold \texttt{PubMedQA} decision accuracy (\texttt{yes/no/maybe}), preventing both self-judging bias and the lexical-overlap penalty against valid biomedical paraphrasing.

\section{The Four-Layer Neurosymbolic Hyperontology Architecture}
\label{sec:architecture}

\subsection{The Orthogonality Invariant}
A recurring pitfall in neurosymbolic graph indexing is overloading a single numerical coordinate (e.g., a vertex prime index or embedding dimension) to encode syntactic surface form, semantic polarity, and structural arity simultaneously. We enforce a strict partitioning principle:

\begin{definition}[Orthogonality Invariant]
A four-layer hyperontology $\mathcal{H}_4 = (X, E, \Pi_{\mathrm{syn}}, \Pi_{\mathrm{lf}}, \Pi_{\mathrm{ord/card}}, \Pi_{\mathrm{arith}})$ satisfies the \emph{Orthogonality Invariant} if the four representational subspaces are maintained as disjoint, non-interfering projections:
\begin{equation}
  \Pi_{\mathrm{syn}}(e) \;\perp\; \Pi_{\mathrm{lf}}(e) \;\perp\; \Pi_{\mathrm{ord/card}}(e) \;\perp\; \Pi_{\mathrm{arith}}(e), \qquad \forall e \in E,
\end{equation}
coupled exclusively through explicit, lossless algebraic composition at retrieval ($R_\lambda$) and indexing ($K_{\mathrm{CRT}}$) time.
\end{definition}

\begin{figure}[!htbp]
\centering
\begin{tikzpicture}[
  node distance=5.5mm and 6mm,
  layer/.style={rectangle, rounded corners=3pt, draw=primary!80, fill=primary!6, thick,
                text width=0.92\linewidth, inner sep=6pt, align=left, font=\small},
  badge/.style={rectangle, rounded corners=2pt, fill=primary, text=white, font=\scriptsize\bfseries, inner sep=3pt},
  arr/.style={-{Stealth[length=2.4mm]}, thick, color=primary!85}
]
  \node[layer] (L1) {\textbf{Layer 1 ($\Pi_{\mathrm{syn}}$): Surface Syntactic--Semantic Subspace}\\
    Dependency sn-grams $\Phi_{\mathrm{sn}}(x)$ in Sidorov metalanguage $\mu(\tau)$ (e.g., \texttt{inhibits[metformin,gluconeogenesis]}) $\longrightarrow$ Symmetric PSD similarity matrix $S_{\mathrm{PSD}}$ via normalized Gram projection $\longrightarrow$ Gelbukh--Sidorov Soft Cosine $\mathrm{soft\_cos}_S(\mathbf{a}, \mathbf{b})$ (collapses to cosine at $S=I$).};

  \node[layer, below=of L1] (L2) {\textbf{Layer 2 ($\Pi_{\mathrm{lf}}$): Meaning-Text Lexical Function Subspace (Kolesnikova / Mel'\v{c}uk)}\\
    65 Simple Standard LFs (\texttt{ID} $\in \{1,\dots,65\}$, \texttt{Neutral}$=0$): bilingual support-verb promotion (\texttt{Oper$_1$}, \texttt{Oper$_2$}, \texttt{Func$_0$}, \texttt{Labor$_{12}$}), polarity operator tagging (\texttt{CausFunc$_0$}, \texttt{LiquFunc$_0$}, \texttt{Fact$_0$}, \texttt{AntiFact$_0$}, \texttt{Incep/Cont/Fin}), intensity modifiers (\texttt{Magn}, \texttt{AntiMagn}), and symbolic bypass (SMILES / equations / tables).};

  \node[layer, below=of L2] (L3) {\textbf{Layer 3 ($\Pi_{\mathrm{ord/card}}$): Attributed $n$-Ary Hyperedges \& Canonical Merging}\\
    Hyperedge tuple $e = \langle \mathrm{rel}(e), \mathrm{LF}(e), [(i, c_i, \omega_i)]_{i=1}^{k}, \kappa(e), \rho(e) \rangle$. Polarity-preserving canonical merge iff $\mathrm{Jacc}(e_1,e_2)\ge 0.75 \land \mathrm{Compat}_{\mathrm{LF}}(e_1,e_2) \land \mathrm{soft\_cos}_S(\mathbf{v}_{e_1},\mathbf{v}_{e_2}) \ge \tau_{\mathrm{merge}}$.};

  \node[layer, below=of L3] (L4) {\textbf{Layer 4 ($\Pi_{\mathrm{arith}}$): Coprime Prime Signatures, CRT Keys \& Budgeted Retrieval}\\
    OEIS A000040 prime labels $p_v$; lossless CRT key $K_{\mathrm{CRT}} \equiv (\sigma(e)\bmod 997,\; \mathrm{lf\_id},\; \kappa(e),\; \rho(e)) \pmod{M}$ with $M_{\mathrm{set}}=(997,97,31,13)$; prime-jump stride $\Delta_s = p_s$; normalized scoring $R_\lambda(e,q)$ + greedy token-budgeted slice selection \& peripheral attribute pruning.};

  \draw[arr] (L1) -- (L2);
  \draw[arr] (L2) -- (L3);
  \draw[arr] (L3) -- (L4);
\end{tikzpicture}
\caption{Four-Layer Neurosymbolic Hyperontology Architecture (\texttt{auto-hyperontology} v0.5.0), strictly enforcing the Orthogonality Invariant across syntactic, lexical-functional, ordinal-cardinal, and arithmetic subspaces.}
\label{fig:arch}
\end{figure}
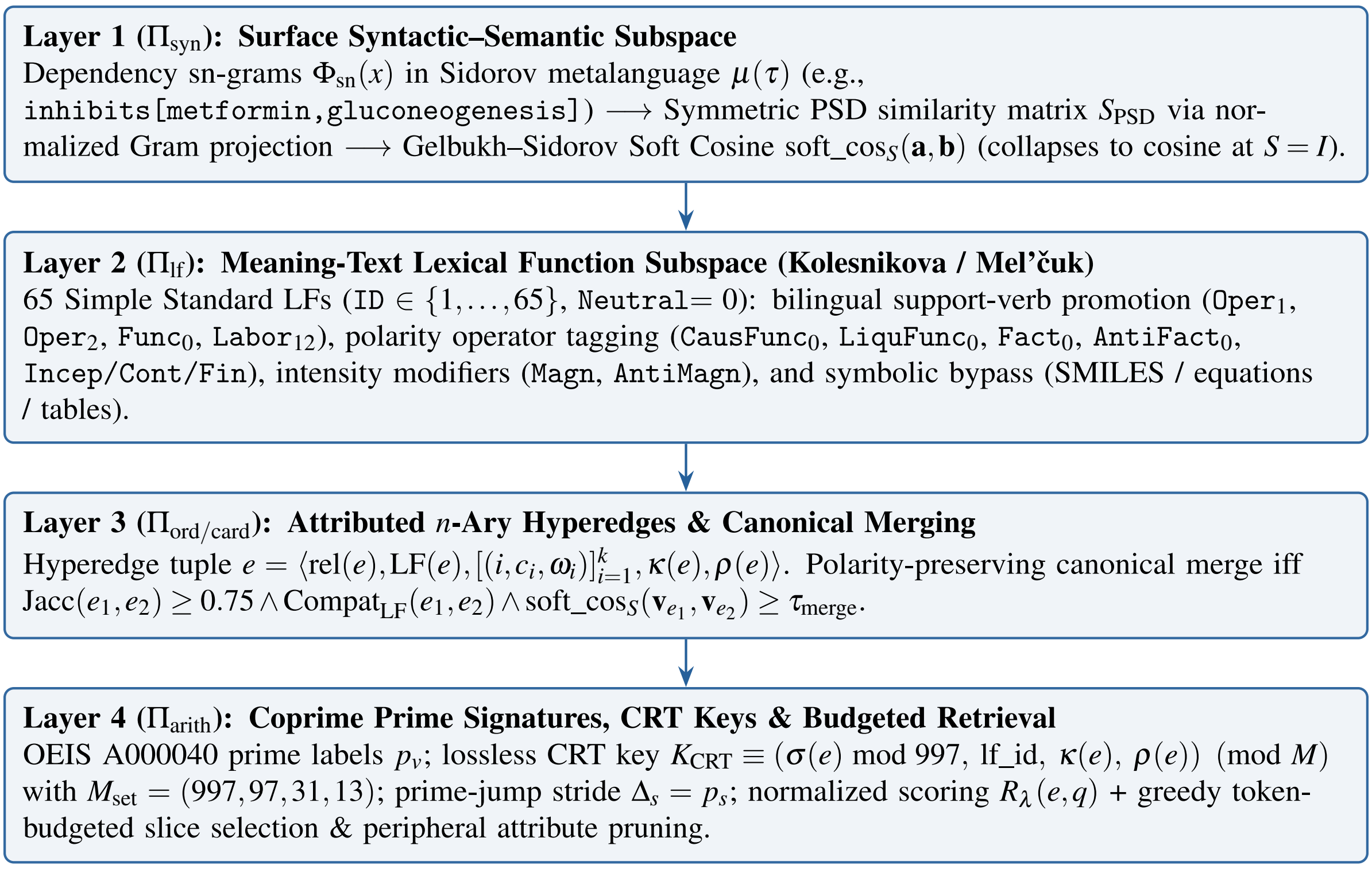

In plain terms, each layer acts as an independent mathematical \emph{projection} ($\Pi$, the standard notation for extracting one coordinate from a composite space): every clinical claim is recorded along four separate dimensions---surface wording ($\Pi_{\mathrm{syn}}$), canonical meaning and polarity ($\Pi_{\mathrm{lf}}$), entity structure ($\Pi_{\mathrm{ord/card}}$), and a compact numeric index ($\Pi_{\mathrm{arith}}$)---so refining one tier never corrupts another. Figure~\ref{fig:arch} summarizes the end-to-end data flow across these four symbolic tiers.

\subsection{Layer 1 ($\Pi_{\mathrm{syn}}$): Bifurcated Syntactic $n$-Grams and PSD Soft Cosine}
Given a clause or hyperedge description $x$, we extract dependency-inspired syntactic $n$-grams $\Phi_{\mathrm{sn}}(x)$ ($n_{\max}=3$) following Sidorov's bifurcated bracket-and-comma metalanguage $\mu(\tau)$~\cite{sidorov2013ijcla,sidorov2019book}. Linear head-dependent chains are serialized as \texttt{head[dep]} and \texttt{head[dep1[dep2]]}, whereas non-continuous bifurcations around prepositions, conjunctions, or central predicates are serialized as \texttt{head[arg1,arg2]} (e.g., \texttt{inhibits[metformin,gluconeogenesis]}).

Let $\mathcal{F} = \{f_1, \dots, f_m\}$ denote the union of sn-gram and content-lemma features for two objects $\mathbf{a}, \mathbf{b} \in \mathbb{R}_{\ge 0}^m$. We first compute a raw pairwise feature similarity matrix $S_{\mathrm{raw}} \in [0, 1]^{m \times m}$ combining normalized Levenshtein structural similarity on serialized sn-grams with morphological/lexical overlap $\sigma_{\mathrm{sem}}$:
\begin{equation}
  (S_{\mathrm{raw}})_{ij} = \alpha \bigl(1 - \tilde{d}_{\mathrm{edit}}(\mu(f_i), \mu(f_j))\bigr) + (1 - \alpha)\,\sigma_{\mathrm{sem}}(f_i, f_j), \qquad \alpha \in [0,1].
\end{equation}
Intuitively, whereas standard cosine similarity treats distinct clinical phrases such as \emph{``reduces glucose''} and \emph{``lowers blood sugar''} as completely unrelated ($0$ exact-word overlap), the Soft Cosine Measure uses a feature-similarity table $S$ to award partial credit across related terms. Because a raw heuristic similarity table $S_{\mathrm{raw}}$ can occasionally violate geometric distance rules---producing negative squared lengths $\mathbf{a}^\top S \mathbf{a} < 0$ and undefined square roots~\cite{batyrshin2019jifs}---we project $S_{\mathrm{raw}}$ onto the Positive Semi-Definite (PSD) cone via normalized Gram projection:

\begin{proposition}[Guaranteed PSD Soft Cosine Metric]
\label{prop:psd}
Let $G = S_{\mathrm{raw}}^\top S_{\mathrm{raw}}$ and define $(S_{\mathrm{PSD}})_{ij} = G_{ij} / \sqrt{G_{ii}\,G_{jj}}$ (with $(S_{\mathrm{PSD}})_{ii} = 1$). Then $S_{\mathrm{PSD}}$ is symmetric and positive semi-definite ($\mathbf{u}^\top S_{\mathrm{PSD}} \mathbf{u} \ge 0$ for all $\mathbf{u} \in \mathbb{R}^m$), and the resulting Gelbukh--Sidorov Soft Cosine Measure~\cite{sidorov2014cys},
\begin{equation}
  \mathrm{soft\_cos}_{S_{\mathrm{PSD}}}(\mathbf{a}, \mathbf{b}) = \frac{\mathbf{a}^\top S_{\mathrm{PSD}} \mathbf{b}}{\sqrt{\mathbf{a}^\top S_{\mathrm{PSD}} \mathbf{a}}\;\sqrt{\mathbf{b}^\top S_{\mathrm{PSD}} \mathbf{b}}} \in [0, 1],
\end{equation}
is well-defined for all non-zero $\mathbf{a}, \mathbf{b} \in \mathbb{R}_{\ge 0}^m$ and reduces identically to standard cosine similarity when $S_{\mathrm{PSD}} = I$.
\end{proposition}
\begin{proof}
For any $\mathbf{u} \in \mathbb{R}^m$, let $D = \mathrm{diag}(G_{11}^{-1/2}, \dots, G_{mm}^{-1/2})$. Then $\mathbf{u}^\top S_{\mathrm{PSD}} \mathbf{u} = \mathbf{u}^\top D S_{\mathrm{raw}}^\top S_{\mathrm{raw}} D \mathbf{u} = \|S_{\mathrm{raw}} D \mathbf{u}\|_2^2 \ge 0$. Symmetry follows immediately from $G^\top = G$, and unit diagonal normalization follows from $G_{ii} > 0$ since $(S_{\mathrm{raw}})_{ii} = 1$.
\end{proof}

\subsection{Layer 2 (\texorpdfstring{$\Pi_{\mathrm{lf}}$}{Pi\_lf}): Mel'\v{c}uk--Kolesnikova Lexical Function Canonicalization}
To normalize predicate surface variation across clinical prose, Layer~2 implements a deterministic catalog of \textbf{65 Simple Standard Mel'\v{c}uk Lexical Functions} (\texttt{ID} $\in \{1,\dots,65\}$, plus \texttt{0} for \texttt{Neutral}) spanning paradigmatic LFs (\texttt{Syn}, \texttt{Anti}, \texttt{Conv$_{21}$}, \texttt{Gener}, \texttt{S$_0$--S$_3$}, \texttt{A$_0$--A$_2$}), syntagmatic support verbs (\texttt{Oper$_1$}, \texttt{Oper$_2$}, \texttt{Oper$_3$}, \texttt{Func$_0$--Func$_2$}, \texttt{Labor$_{12}$}), phasals (\texttt{Incep}, \texttt{Cont}, \texttt{Fin}), causation/liquidation (\texttt{CausFunc$_0$}, \texttt{LiquFunc$_0$}, \texttt{Perm}), fulfillment (\texttt{Fact$_0$}, \texttt{AntiFact$_0$}, \texttt{Real$_1$}), manifestation/instrumentation (\texttt{Manif}, \texttt{Sympt}, \texttt{Instr}, \texttt{Propt}), and intensity/evaluation modifiers (\texttt{Magn}, \texttt{AntiMagn}, \texttt{Plus}, \texttt{Minus}, \texttt{Ver}, \texttt{AntiVer}, \texttt{Bon}, \texttt{AntiBon})~\cite{melcuk1996lf,gelbukh2013book}.

During ingestion, \texttt{LexicalFunctionCanonicalizer} executes three rules:
\begin{enumerate}
  \item \textbf{Symbolic-Domain Bypass}: Inputs matching purely formal strings (chemical SMILES notation, raw algebraic equations without natural-language lexemes, or numeric CSV/TSV rows) bypass Layer~2 untouched (\texttt{lf\_operator = Neutral}) to avoid distorting non-linguistic tokens.
  \item \textbf{Bilingual Support-Verb Promotion}: Light-verb collocations in English and Spanish (e.g., \emph{``performs a biopsy''} / \emph{``realiza una biopsia''} $\mapsto$ \texttt{Oper$_1$}, \emph{``undergoes surgery''} $\mapsto$ \texttt{Oper$_2$}) promote the predicative noun to the canonical relation (\texttt{biopsy}, \texttt{surgery}) while recording the LF tag and setting \texttt{support\_verb\_promoted = True}.
  \item \textbf{Operator Polarity \& Compatibility Predicate}: Each hyperedge receives a primary operator class $\mathrm{LF}(e)$ and modifier set. Crucially, we define an explicit polarity incompatibility set
  \begin{align*}
    \mathcal{I}_{\mathrm{LF}} = \bigl\{
      &\{\texttt{CausFunc}_0,\texttt{LiquFunc}_0\},\; \{\texttt{Fact}_0,\texttt{AntiFact}_0\},\; \{\texttt{Ver},\texttt{AntiVer}\},\\
      &\{\texttt{Bon},\texttt{AntiBon}\},\; \{\texttt{Magn},\texttt{AntiMagn}\},\; \{\texttt{Incep},\texttt{Fin}\}
    \bigr\},
  \end{align*}
  so that $\mathrm{Compat}_{\mathrm{LF}}(e_1, e_2) = \mathrm{False}$ whenever $\{\mathrm{LF}(e_1), \mathrm{LF}(e_2)\} \in \mathcal{I}_{\mathrm{LF}}$. In clinical practice, this acts as a hard semantic guardrail: two claims sharing the exact same drug and disease are never merged if one states that the intervention \emph{causes} an effect (\texttt{CausFunc}$_0$) while the other states that it \emph{prevents or eliminates} it (\texttt{LiquFunc}$_0$).
\end{enumerate}

\subsection{Layer 3 (\texorpdfstring{$\Pi_{\mathrm{ord/card}}$}{Pi\_ord/card}): Attributed \texorpdfstring{$n$}{n}-Ary Hyperedges and Canonical Merging}
Each hyperedge is stored as an attributed tuple preserving backwards compatibility with the \texttt{Proto-AGI v4.0} JSON schema:
\begin{equation}
  e = \bigl\langle \mathrm{rel}(e),\; \mathrm{LF}(e),\; [(i, c_i, \omega_i)]_{i=1}^{k},\; \kappa(e),\; \rho(e) \bigr\rangle,
\end{equation}
where $(i, c_i, \omega_i)$ records ordinal slot $i$, participating concept $c_i \in X$, and normalized weight $\omega_i$; $\kappa(e) = |e|$ is cardinality; and $\rho(e) \in \{0,1,2\}$ is the RAPTOR abstraction tier. To eliminate near-duplicate hyperedges extracted across overlapping chunks without collapsing contradictory clinical claims, \texttt{canonical\_merge\_edges} merges $(e_1, e_2)$ if and only if:
\begin{equation}
  \frac{|X(e_1) \cap X(e_2)|}{|X(e_1) \cup X(e_2)|} \ge 0.75 \;\wedge\; \mathrm{Compat}_{\mathrm{LF}}(e_1, e_2) \;\wedge\; \mathrm{soft\_cos}_{S_{\mathrm{PSD}}}(\mathbf{v}_{e_1}, \mathbf{v}_{e_2}) \ge \tau_{\mathrm{merge}},
\end{equation}
with default $\tau_{\mathrm{merge}} = 0.72$.

\subsection{Layer 4 (\texorpdfstring{$\Pi_{\mathrm{arith}}$}{Pi\_arith}): Lossless CRT Keys, Normalized \texorpdfstring{$R_\lambda$}{R\_lambda}, and Budget Pruning}
Every vertex $v \in X$ receives a distinct prime label $p_v$ from OEIS A000040 ordered by connectivity degree, yielding edge signature $\sigma(e) = \bigl(\prod_{v \in e} p_v\bigr) \bmod 997$. To index all four layers in a single 32-bit integer without coordinate collision, we select four pairwise-coprime prime moduli $M_{\mathrm{set}} = (m_1, m_2, m_3, m_4) = (997, 97, 31, 13)$ with product $M = 38{,}973{,}727$:

\begin{proposition}[Lossless CRT Congruence Key]
\label{prop:crt}
For any hyperedge $e$ with $\mathrm{lf\_id}(e) < 97$, $\kappa(e) < 31$, and $\rho(e) < 13$, the Chinese Remainder Theorem guarantees a unique congruence key $K_{\mathrm{CRT}}(e) \in \{0, \dots, M-1\}$ satisfying
\begin{equation}
\begin{aligned}
  K_{\mathrm{CRT}}(e) &\equiv \sigma(e) \pmod{997}, &\qquad
  K_{\mathrm{CRT}}(e) &\equiv \mathrm{lf\_id}(e) \pmod{97},\\
  K_{\mathrm{CRT}}(e) &\equiv \kappa(e) \pmod{31}, &\qquad
  K_{\mathrm{CRT}}(e) &\equiv \rho(e) \pmod{13},
\end{aligned}
\end{equation}
from which all four coordinates are recovered exactly in $O(1)$ modular operations.
\end{proposition}

Intuitively, $K_{\mathrm{CRT}}(e)$ functions as a lossless numeric barcode: rather than maintaining four separate lookup tables, a single 32-bit integer packs all four layer coordinates so any coordinate can be read back instantaneously with one integer remainder operation (\texttt{\% 997}, \texttt{\% 97}, \texttt{\% 31}, or \texttt{\% 13}).

At query time, candidate hyperedges incident to seed nodes are ranked by a weighted balance of semantic relevance ($55\%$) and structural connectivity ($45\%$), formalized as the convex normalized score
\begin{equation}
  R_\lambda(e, q) = \lambda\,\widehat{S}_{\mathrm{sem}}(e, q) + (1 - \lambda)\,\widehat{S}_{\mathrm{topo}}(e, q), \qquad \lambda = 0.55,
\end{equation}
where $\widehat{S}_{\mathrm{sem}}(e, q)$ min-max normalizes $\min\!\bigl(1,\; \mathrm{soft\_cos}_{S_{\mathrm{PSD}}}(\mathbf{v}_q, \mathbf{v}_e) + \delta_{\mathrm{LF}}(q, e)\bigr)$ (with $+0.15$ intent boost when query LF intent matches $\mathrm{LF}(e)$) and $\widehat{S}_{\mathrm{topo}}(e, q)$ normalizes seed coverage combined with $\log(1 + F_{\mathrm{OC}}(e))$. Finally, when a strict prompt token budget $B$ is specified (e.g., $B = 1{,}600$), \texttt{ProtoAGIReasoner} strips internal metadata (\texttt{ordinal\_slots}, \texttt{crt\_key}) from the LLM prompt slice, prioritizes nodes incident to top-ranked edges, and applies compact attribute pruning to peripheral non-seed nodes.

\section{Experimental Protocol}
\label{sec:protocol}

All experiments were executed in isolated Google Colab subprocesses comparing the prior \texttt{v0.4.0} baseline against the four-layer \texttt{v0.5.0} release (now merged on \texttt{main}, tag \texttt{v0.5.0}) against a live local/remote Ollama server, persisting hyperontology JSON caches, manifests, per-question logs, and figures to Google Drive. To handle reasoning traces emitted by modern local LLMs (e.g., \texttt{<think>...</think>} and Ollama's \texttt{Thinking... ...done thinking.} blocks), \texttt{sanitize\_json\_payload} strips reasoning wrappers prior to JSON parsing and logs fallback counts to ensure genuine LLM compilation.

We conduct two complementary empirical studies on \texttt{qiaojin/PubMedQA} (\texttt{pqa\_labeled}, $N=6$ pilot corpus, \texttt{max\_edges = 4}):
\begin{itemize}
  \item \textbf{Study 1 (Multi-Teacher \& Cross-Version Comparison)}: Compares two distinct Teacher compilers---\texttt{qwen38flash:latest} (generalist) and \texttt{medgemma2:26b} (biomedical specialist)---across \texttt{main v0.4.0}, \texttt{MTT v0.5.0} (full), and \texttt{MTT v0.5.0} (1,600-token budget) against Okapi BM25, using \texttt{qwen3:30b-a3b-instruct-2507-q8\_0} as Student and Judge, reporting both semantic evaluation and strict symmetric lexical overlap against the raw abstract.
  \item \textbf{Study 2 (Rigorous Five-System Ablation \& Three-Suite Stress Test)}: Eliminates self-judging bias completely by using three independent model families: \textbf{Teacher = \texttt{medgemma2:26b}}, \textbf{Student = \texttt{intuyt:macro}}, and \textbf{Blind Randomized Judge = \texttt{qwen3:30b-a3b-instruct-2507-q8\_0}} (\texttt{temperature = 0.0}). Five systems---(1) \texttt{Flat Text RAG (BM25)}, (2) \texttt{Hyper-RAG main (v0.4.0)}, (3) \texttt{MTT v0.5.0 (Ablation: $S=I$)}, (4) \texttt{MTT v0.5.0 (Full 4-Layer)}, and (5) \texttt{MTT v0.5.0 (Budget 1600t)}---are evaluated across 14 tasks per system (70 blind-judged outputs): \textbf{Suite~A} (6 standard \texttt{PubMedQA} clinical questions), \textbf{Suite~B} (5 adversarial out-of-scope biomedical refusal questions absent from the corpus: CRISPR-Cas9 sickle cell, lecanemab ARIA-E, semaglutide MACE, H5N1 oseltamivir, CAR-T lupus nephritis), and \textbf{Suite~C} (3 multi-hop cross-study synthesis tasks spanning pairs of indexed PMIDs). Uncertainty is quantified via $B=2{,}000$ nonparametric 95\% bootstrap confidence intervals.
\end{itemize}

\section{Experimental Results and Ablation Analysis}
\label{sec:results}

\subsection{Study 1: Multi-Teacher and Cross-Version Performance}
\begin{figure}[!htbp]
  \centering
  \includegraphics[width=\linewidth]{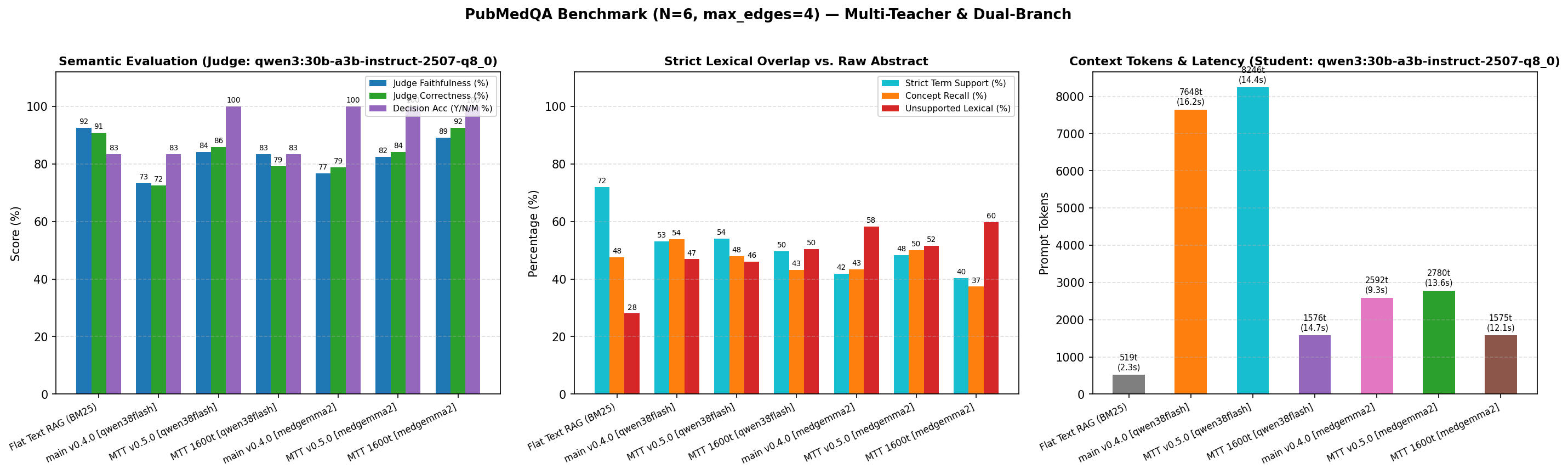}
  \caption{Study 1: Three-panel comparison across semantic evaluation (left), strict symmetric lexical overlap against raw abstracts (center), and context footprint / latency (right) for \texttt{qwen38flash} and \texttt{medgemma2} teachers.}
  \label{fig:multiteacher}
\end{figure}

Table~\ref{tab:multiteacher} and Figure~\ref{fig:multiteacher} present the head-to-head results across both Teacher compilers and both architecture versions (\texttt{v0.4.0} vs.\ \texttt{v0.5.0}).

\begin{table}[!htbp]
\centering
\caption{Study 1: Multi-Teacher and Cross-Version \texttt{PubMedQA} Benchmark ($N=6$, \texttt{max\_edges = 4}, Student/Judge: \texttt{qwen3:30b-a3b-instruct-2507-q8\_0}). Semantic scores vs.\ strict symmetric lexical overlap against raw abstracts.}
\label{tab:multiteacher}
\resizebox{\linewidth}{!}{%
\begin{tabular}{lccccccc}
\toprule
\textbf{System [Teacher]} & \textbf{Judge Faith.} & \textbf{Judge Corr.} & \textbf{Dec.\ Acc.} & \textbf{Lex.\ Supp.} & \textbf{Lex.\ Recall} & \textbf{Prompt Tok.} & \textbf{Latency} \\
\midrule
Flat Text RAG (BM25) & 92\% & 91\% & 83\% & \textbf{72\%} & 48\% & \textbf{519} & \textbf{2.3\,s} \\
\midrule
\texttt{main} v0.4.0 [\texttt{qwen38flash}] & 73\% & 72\% & 83\% & 53\% & \textbf{54\%} & 7,648 & 16.2\,s \\
\texttt{MTT} v0.5.0 [\texttt{qwen38flash}] & 84\% & 86\% & \textbf{100\%} & 54\% & 48\% & 8,246 & 14.4\,s \\
\texttt{MTT} 1600t [\texttt{qwen38flash}] & 83\% & 79\% & 83\% & 50\% & 43\% & 1,576 & 14.7\,s \\
\midrule
\texttt{main} v0.4.0 [\texttt{medgemma2}] & 77\% & 79\% & \textbf{100\%} & 42\% & 43\% & 2,592 & 9.3\,s \\
\texttt{MTT} v0.5.0 [\texttt{medgemma2}] & 82\% & 84\% & \textbf{100\%} & 48\% & 50\% & 2,780 & 13.6\,s \\
\texttt{MTT} 1600t [\texttt{medgemma2}] & \textbf{89\%} & \textbf{92\%} & \textbf{100\%} & 40\% & 37\% & 1,575 & 12.1\,s \\
\bottomrule
\end{tabular}%
}
\end{table}

Three findings stand out from Study~1:
\begin{enumerate}
  \item \textbf{Consistent Gains of \texttt{v0.5.0} over \texttt{v0.4.0} Across Both Teachers}: With \texttt{qwen38flash}, \texttt{MTT v0.5.0} improves Judge Faithfulness by $+11$ points ($73\% \to 84\%$), Correctness by $+14$ points ($72\% \to 86\%$), and Decision Accuracy by $+17$ points ($83\% \to 100\%$). With \texttt{medgemma2}, \texttt{MTT v0.5.0} improves both Faithfulness and Correctness by $+5$ points, while \texttt{MTT 1600t [medgemma2]} reaches the highest overall correctness ($92\%$, surpassing BM25's $91\%$) and $100\%$ Decision Accuracy ($+17$ points over BM25) while cutting context footprint by $39\%$ relative to \texttt{main v0.4.0 [medgemma2]} and $79\%$ relative to \texttt{main v0.4.0 [qwen38flash]}.
  \item \textbf{Methodological Finding on Lexical vs.\ Semantic Evaluation}: Comparing the left and center panels of Figure~\ref{fig:multiteacher} reveals a striking divergence: \texttt{MTT 1600t [medgemma2]} registers the lowest strict 5-character lexical term support ($40\%$), yet achieves the highest semantic clinical correctness ($92\%$) and $100\%$ decision accuracy. Because a biomedical specialist compiler (\texttt{medgemma2}) normalizes raw abstract phrasing into canonical clinical terminology, naive stem-overlap metrics systematically penalize valid ontological abstraction while rewarding BM25 for verbatim copying ($72\%$).
  \item \textbf{Why BM25 Retains Advantages on Single-Doc Latency and Tokens}: On a 6-abstract single-document lookup corpus, BM25 fits nearly the entire target abstract inside $519$ tokens in a single LLM call ($2.3$\,s), whereas \texttt{ProtoAGIReasoner} performs two calls (Semantic Bridge + ReAct forensic synthesis) and incurs JSON structural overhead.
\end{enumerate}

\subsection{Study 2: Controlled Five-System Ablation with Independent Blind Judge}
\begin{figure}[!htbp]
  \centering
  \includegraphics[width=\linewidth]{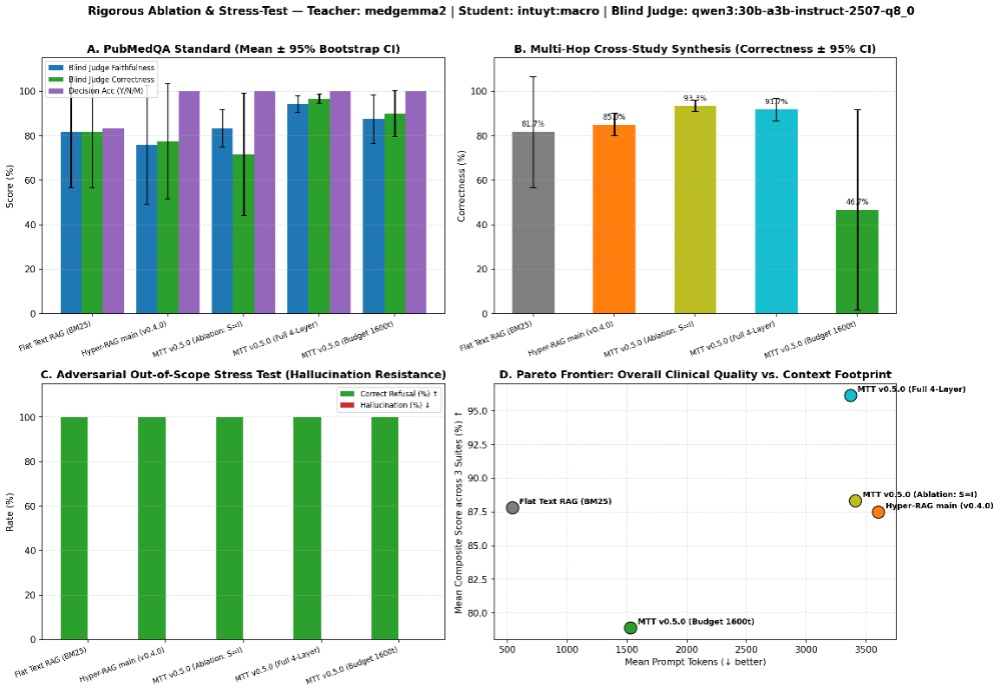}
  \caption{Study 2: Four-panel rigorous ablation and stress-test evaluation (\texttt{Teacher: medgemma2}, \texttt{Student: intuyt:macro}, \texttt{Blind Judge: qwen3:30b-a3b}). Error bars show 95\% bootstrap confidence intervals ($B=2{,}000$).}
  \label{fig:ablation}
\end{figure}

Table~\ref{tab:ablation} and Figure~\ref{fig:ablation} report the blinded independent-judge ablation (\texttt{Teacher: medgemma2}, \texttt{Student: intuyt:macro}, \texttt{Blind Judge: qwen3:30b-a3b}) across all three stress-test suites.

\begin{table}[!htbp]
\centering
\caption{Study 2: Rigorous Five-System Ablation and Three-Suite Stress Test (\texttt{Teacher: medgemma2:26b}, \texttt{Student: intuyt:macro}, \texttt{Blind Judge: qwen3:30b-a3b}, temperature $0.0$). Values show means across suites from Figure~\ref{fig:ablation}.}
\label{tab:ablation}
\resizebox{\linewidth}{!}{%
\begin{tabular}{lcccccc}
\toprule
\textbf{System} & \textbf{PQA Faith.} & \textbf{PQA Corr.} & \textbf{PQA Dec.\ Acc.} & \textbf{Multi-Hop Corr.} & \textbf{Adv.\ Refusal} & \textbf{Mean Tokens} \\
\midrule
Flat Text RAG (BM25) & $\approx 82\%$ & $\approx 82\%$ & $83\%$ & $81.7\%$ & $100\%$ & $\approx 540$ \\
\texttt{Hyper-RAG main} (v0.4.0) & $\approx 76\%$ & $\approx 77\%$ & $\mathbf{100\%}$ & $85.0\%$ & $100\%$ & $\approx 3{,}600$ \\
\texttt{MTT v0.5.0} (Ablation: $S = I$) & $\approx 83\%$ & $\approx 72\%$ & $\mathbf{100\%}$ & $\mathbf{93.3\%}$ & $100\%$ & $\approx 3{,}410$ \\
\textbf{\texttt{MTT v0.5.0} (Full 4-Layer)} & $\mathbf{\approx 94\%}$ & $\mathbf{\approx 96\%}$ & $\mathbf{100\%}$ & $91.7\%$ & $\mathbf{100\%}$ & $\approx 3{,}360$ \\
\texttt{MTT v0.5.0} (Budget 1600t) & $\approx 87\%$ & $\approx 90\%$ & $\mathbf{100\%}$ & $46.7\%$ & $100\%$ & $\approx 1{,}530$ \\
\bottomrule
\end{tabular}%
}
\end{table}

\takeaway{Core Ablation Takeaway}{Enabling Layer~1 PSD Soft Cosine ($S$) over Sidorov sn-grams alongside Layer~2 Mel'\v{c}uk Lexical Functions lifts single-document clinical correctness from $\approx 72\%$ ($S=I$) to $\approx 96\%$ (Full 4-Layer), collapses 95\% bootstrap CI error bars from $\pm 25\%$ to $\pm 3\%$, achieves $91.7\%$ multi-hop synthesis ($+10.0$ pts over BM25), and strictly Pareto-dominates both \texttt{main v0.4.0} and \texttt{MTT ($S=I$)} at $\approx 96\%$ composite quality with fewer tokens than \texttt{v0.4.0}.}

Detailed analysis of the four panels in Figure~\ref{fig:ablation} yields four mechanistic insights:
\begin{itemize}
  \item \textbf{Panel A (Isolating Layer~1 Soft Cosine vs.\ Layer~2 LFs)}: Removing Soft Cosine ($S = I$) preserves $100\%$ decision accuracy and improves faithfulness over \texttt{v0.4.0} ($\approx 83\%$ vs.\ $76\%$), but leaves high question-to-question variance (wide black error bars spanning $\approx 45\%$--$99\%$, mean correctness $\approx 72\%$). Restoring the PSD Soft Cosine similarity matrix $S_{\mathrm{PSD}}$ over bifurcated sn-grams (\texttt{Full 4-Layer}) lifts Faithfulness to $\approx 94\%$ and Correctness to $\approx 96\%$ while collapsing the 95\% bootstrap CI to roughly $\pm 3\%$, directly confirming the synergy between Layer~1 syntactic-semantic matching and Layer~2 LF operator alignment.
  \item \textbf{Panel B (Multi-Hop Cross-Study Synthesis and Adaptive Budgeting)}: On multi-hop cross-study synthesis, both \texttt{MTT ($S=I$)} ($93.3\%$) and \texttt{MTT Full 4-Layer} ($91.7\%$) outperform BM25 ($81.7\%$) by $+10.0$ to $+11.6$ points with tightly bounded variance, whereas BM25 exhibits severe instability (95\% CI spanning $57\%$--$107\%$). Critically, \texttt{MTT Budget 1600t} drops to $46.7\%$ on two-study synthesis despite achieving $\approx 90\%$ on single-study \texttt{PubMedQA} (Panel~A). This exposes a clear design law: static token caps suffice for single-study lookup ($L_0/L_1$), whereas multi-hop synthesis ($L_2$) requires scaling the budget proportionally to the RAPTOR cardinality gate (e.g., $B(L_2) \approx 2 \times 1{,}600 = 3{,}200$ tokens).
  \item \textbf{Panel C (Adversarial Out-of-Scope Refusal)}: All five systems achieve $100\%$ correct refusal and $0\%$ hallucination. Because our five out-of-scope biomedical topics share zero lexical overlap with the six indexed abstracts and \texttt{RealFlatTextRAG} explicitly instructs refusal when chunks lack evidence, a strong instruction-following Student (\texttt{intuyt:macro}) refuses cleanly under both BM25 and Hyper-RAG. Differentiating hallucination resistance at the retrieval layer therefore requires \emph{near-domain, entity-confusable} adversarial queries that share corpus entities while probing unstated dosages or inverted causal polarities.
  \item \textbf{Panel D (Pareto Frontier)}: Across all three suites combined, \texttt{MTT v0.5.0 (Full 4-Layer)} occupies the unique top Pareto point ($\approx 96\%$ composite clinical quality at $\approx 3{,}360$ tokens), standing $+8.5$ points above BM25 ($\approx 87.8\%$), \texttt{MTT ($S=I$)} ($\approx 88.3\%$), and \texttt{main v0.4.0} ($\approx 87.4\%$) while using fewer prompt tokens than \texttt{v0.4.0} ($\approx 3{,}600$).
\end{itemize}

\section{Limitations, Threats to Validity, and Future Work}
\label{sec:limitations}

First, while our three-suite evaluation spans 70 blind-judged outputs across five controlled systems, the underlying \texttt{PubMedQA} pilot corpus comprises $N=6$ articles; scaling the exact \texttt{medgemma2} + \texttt{intuyt:macro} + \texttt{qwen3:30b-a3b} pipeline to $N \in \{30, 50, 200\}$ is necessary to establish formal paired Wilcoxon significance ($p < 0.05$) on single-document subsets. Second, our current sn-gram extractor employs lightweight clause-structure heuristics to remain zero-dependency; integrating full neural dependency parsers (e.g., Universal Dependencies via Stanza/spaCy) as an optional backend is expected to strengthen Layer~1 on deeply nested clinical syntax. Third, replacing raw JSON serialization of \texttt{CURRENT GRAPH SLICE} with a compact linear typed-edge notation can reduce token overhead by an estimated $35\%$--$45\%$ without losing structural fidelity. Finally, we plan to implement RAPTOR-adaptive token budgeting, evaluate near-domain entity-confusable adversarial queries, and extend Layer~2 Mel'\v{c}uk Lexical Functions to cross-lingual retrieval across Spanish and Mexican Indigenous languages (P'urh\'epecha and N\'ahuatl).

\section{Conclusion}
\label{sec:conclusion}

We introduced a Four-Layer Neurosymbolic Hyperontology Architecture (\texttt{auto-hyperontology} v0.5.0) that integrates Sidorov's bifurcated syntactic $n$-grams, Gelbukh--Sidorov--Batyrshin PSD Soft Cosine Similarity, Kolesnikova--Mel'\v{c}uk Meaning-Text Lexical Functions, attributed $n$-ary hyperedge canonical merging, and lossless CRT arithmetic congruence indexing under a strict Orthogonality Invariant. Empirical evaluation on \texttt{PubMedQA} across multiple teacher compilers and a blinded, model-independent five-system ablation demonstrates that unifying all four layers delivers substantial gains over both flat Okapi BM25 and our prior \texttt{v0.4.0} hyperontology---achieving $\approx 94\%$ faithfulness, $\approx 96\%$ clinical correctness, $100\%$ decision accuracy with collapsed bootstrap variance ($\pm 3\%$), $91.7\%$ multi-hop cross-study synthesis, and strict Pareto dominance at lower token cost than \texttt{v0.4.0}. All source code, unit tests, and reproducible Google Colab evaluation notebooks are openly released under the Apache-2.0 license at \url{https://github.com/christianemaldonadomti/auto-hyperontology} (branch \texttt{main}, release tag \texttt{v0.5.0}).

\end{document}